%% file: main.tex
\documentclass[11pt]{article}

\usepackage[preprint]{acl}
\usepackage{times}
\usepackage{latexsym}
\usepackage[T1]{fontenc}
\usepackage[utf8]{inputenc}
\usepackage{microtype}
\usepackage{inconsolata}
\usepackage{graphicx}
\usepackage{booktabs}
\usepackage{amsmath}
\usepackage{amssymb}
\usepackage{amsthm}
\usepackage{algorithm}
\usepackage{algpseudocode}
\usepackage{xcolor}
\usepackage{xspace}
\usepackage{tikz}
\usetikzlibrary{arrows.meta,positioning,fit,calc}

\newtheorem{proposition}{Proposition}
\newcommand{\method}{\textsc{ValueBranch}\xspace}
\newcommand{\E}{\mathbb{E}}

\title{Branch Where It Matters: Counterfactual Value-Guided Search for Language Model Reasoning}

\author{
Zihan Wang$^{1}$,
Tianyi Zhou$^{2}$,
Rui Lin$^{1}$,
Jie Zhou$^{3}$,
\textbf{Yuchen Huang}$^{1}$,\\
\textbf{Wenbo Gao}$^{1}$,
\textbf{Ziming Wu}$^{1}$\\
$^{1}$School of Computer Science and Technology, Nanjing University of Science and Technology\\
$^{2}$College of Computer Science and Technology, Nanjing University of Aeronautics and Astronautics\\
$^{3}$Computer Science and Technology, Jiangsu Ocean University
}

\begin{document}
\maketitle

\begin{abstract}
Inference-time search improves language-model reasoning, but most search
procedures spend compute according to surface uncertainty, fixed depth, or the
score of a partial trace. These signals do not answer the decision-relevant
question: \emph{would changing this step alter the quality of the final
answer?} We introduce \method, a training-free search algorithm that allocates
branching compute using the \emph{counterfactual intervention value} of each
reasoning checkpoint. The value is estimated by paired, short-horizon
continuations that compare the current step with locally generated
alternatives. An upper-confidence racing procedure concentrates probes on
checkpoints whose intervention value is both high and unresolved; expensive
full continuations are launched only after the consequential checkpoints have
been identified. We formalize the allocation problem as fixed-budget
best-checkpoint identification, prove finite-sample recovery and regret bounds
under bounded verifier noise, and describe a verifier-safe variant that never
discards the original trajectory. In a controlled simulation with sparse
consequential decisions and nuisance linguistic diversity, \method recovers
72.95\% of oracle branch points and closes 87.7\% of the utility gap between
random allocation and an oracle. On five reasoning benchmarks, \method reaches the highest average accuracy
(74.8\%) at $5.0\times$ greedy-equivalent compute, with gains that hold across
two policy models.
\end{abstract}

\section{Introduction}

\begin{figure*}[t]
\centering
\resizebox{\textwidth}{!}{\input{figures/overview.tex}}
\caption{\textbf{Overview of \method{}.} (1)~At every checkpoint of a base
trace, paired short probes compare the base step with local alternatives and
estimate its counterfactual intervention value (CIV, teal) with a confidence
interval; racing spends further probes on unresolved checkpoints near the
top-$K$ boundary. High semantic entropy (gray) need not imply high value: the
paraphrases at $s_2$ and $s_6$ have $\widehat G_t\approx0$, whereas the
confident step at $s_4$ has alternatives with very different downstream
scores. (2)~Full search is launched only at the $K$ selected checkpoints, and
the base trace stays in the candidate pool.}
\label{fig:overview}
\end{figure*}
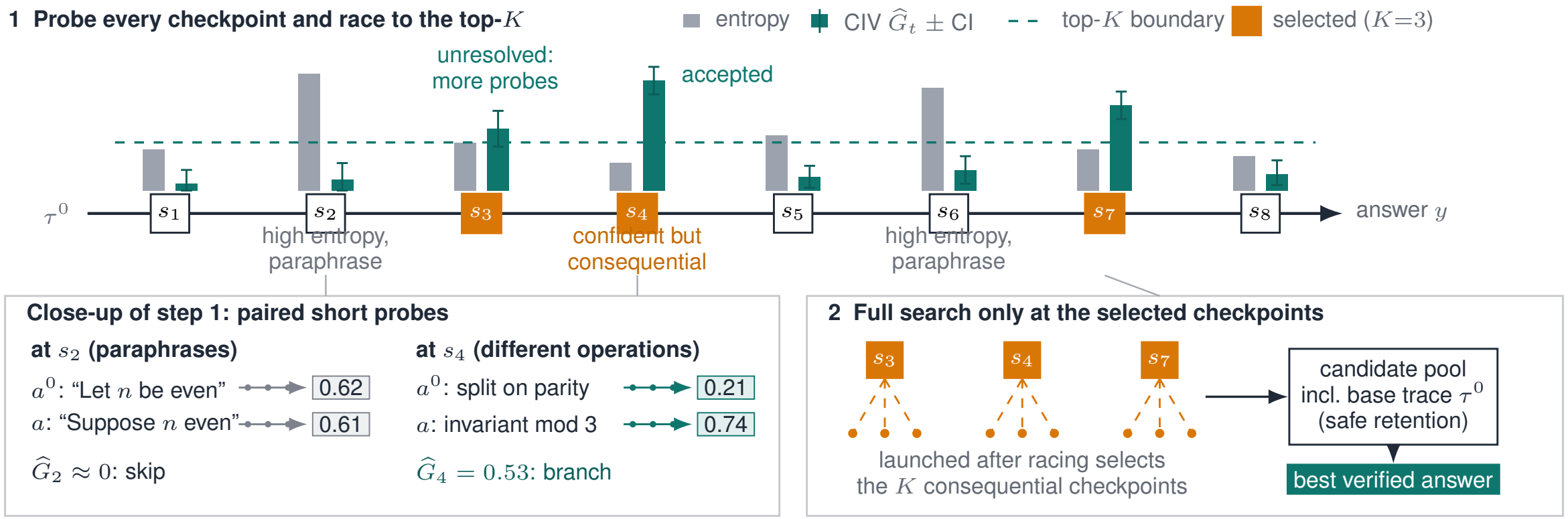

Chain-of-thought prompting exposes intermediate computations that improve
multi-step reasoning \citep{wei2022cot}. Sampling several complete chains and
aggregating their answers further improves robustness
\citep{wang2023selfconsistency}. More structured methods search over partial
traces using trees, planning, or learned verifiers
\citep{yao2023tot,hao2023rap,cobbe2021verifiers}. Together with recent evidence
that inference-time compute can substitute for model scale on some problems
\citep{snell2024scaling,muennighoff2025s1}, these results motivate a practical
question: \emph{where should a fixed inference budget be spent?}

Existing answers commonly branch at every step, at fixed intervals, or where a
model is uncertain. These policies are sensible but conflate two different
phenomena. A model can express the same valid argument in many ways, producing
high token or semantic uncertainty with little effect on the answer.
Conversely, it can make a confident but consequential choice---for example,
selecting the wrong invariant, case split, or tool---where alternative
continuations would produce very different outcomes. Search should target the
second phenomenon.

We therefore treat branching as an \emph{intervention}. Given a checkpoint
$s_t$ and the step $a_t$ selected by the base trajectory, we ask how much final
utility could improve if $a_t$ were replaced while the preceding reasoning
were held fixed. This defines the counterfactual intervention value (CIV),
\begin{equation}
G(s_t,a_t)
=
\E\!\left[\max_{a\in\mathcal{A}(s_t)}
Q(s_t,a)\right] - Q(s_t,a_t),
\label{eq:intro-gain}
\end{equation}
where $Q(s,a)$ is the expected terminal verifier score after taking $a$ and
continuing with the language model. CIV is low for harmless paraphrase
diversity and high when local alternatives change downstream success.

Directly computing Eq.~\ref{eq:intro-gain} is as expensive as exhaustive
search. \method estimates it with short paired probes and allocates those probes
using an upper-confidence rule. It first records checkpoints on a base
trajectory. At each checkpoint it proposes semantically distinct next steps
and briefly continues both the base and alternatives. A cheap value proxy
scores the probes. Successive racing then directs additional probes toward
checkpoints that may belong to the top-$K$ most valuable interventions. Only
those checkpoints receive full, expensive continuations
(Figure~\ref{fig:overview}).

Our contributions are:
\begin{itemize}
    \item We define a decision-sensitive branching objective, CIV, that
    separates consequential alternatives from uncertainty that leaves the
    final decision unchanged.
    \item We give \method, a training-free, budgeted algorithm combining paired
    counterfactual probes, confidence-guided checkpoint racing, and safe
    full-branch execution.
    \item We establish checkpoint-recovery and simple-regret guarantees, and
    state explicitly which guarantees fail under verifier
    misspecification.
    \item We provide a reproducible controlled simulation showing that CIV
    allocation outperforms entropy, confidence, fixed-depth, and random
    proxies when consequential decisions are sparse.
\end{itemize}

\section{Preliminaries}
\label{sec:prelim}

Let $x$ be a problem and $\pi_\theta$ an autoregressive language model. A
reasoning trajectory is partitioned into $T$ semantic steps,
\[
\tau=(a_1,\ldots,a_T,y),
\]
where $a_t$ is a sentence, code action, equation, or other model-defined chunk,
and $y$ is the final answer. The state $s_t=(x,a_{<t})$ contains the fixed
prefix before step $t$. A bounded verifier $V(\tau)\in[0,1]$ may be an exact
checker, unit test, reward model, process model, or a calibrated mixture.

For a candidate next step $a$, define
\begin{equation}
Q_H(s_t,a)
=
\E_{\tau'\sim\pi_\theta(\cdot\mid s_t,a)}
\left[V_H(s_t,a,\tau')\right],
\end{equation}
where $H$ denotes the probe horizon and $V_H$ is a value estimate after $H$
steps. $H=\infty$ recovers terminal verification. Let $\mathcal{A}_t$ contain
the base step $a_t^0$ and $M-1$ diverse alternatives. The intervention value is
\begin{equation}
G_t
=
\max_{a\in\mathcal{A}_t} Q_\infty(s_t,a)
- Q_\infty(s_t,a_t^0).
\label{eq:true-gain}
\end{equation}
The non-negativity follows because the base action remains available.

Given a total inference budget $B$, we divide compute into base generation,
pilot probes $B_p$, and full continuations $B_f$. If a full search can be
launched at only $K$ checkpoints, the allocation problem is
\begin{equation}
\max_{\mathcal{S}\subseteq\{1,\ldots,T\},|\mathcal{S}|=K}
\sum_{t\in\mathcal{S}} G_t.
\label{eq:allocation}
\end{equation}
The additive objective is an approximation: interventions at two checkpoints
can interact. We discuss this limitation in the Limitations section;
empirically, the approximation is most appropriate when full branches are
executed independently from a shared base trajectory.

\section{\method}

\method has four stages, illustrated in Figure~\ref{fig:overview}.

\subsection{Checkpoint Construction}

The base model produces one complete trajectory. We split it at semantic
boundaries rather than individual tokens. Step boundaries can be newline
delimiters, tool calls, executable statements, or sentence boundaries.
Token-level checkpoints are allowed but usually waste probes on incomplete
syntax.

At each $s_t$, the model generates $M-1$ alternatives conditioned on a
diversity instruction such as ``propose a substantively different next
operation.'' Near-duplicate alternatives are clustered by embeddings or
normalized symbolic form. The original $a_t^0$ is always retained.

\subsection{Paired Counterfactual Probes}

For every $a\in\mathcal{A}_t$, we sample $n_{t,a}$ continuations of horizon
$H$ and obtain scores $Z_{t,a}^{(j)}\in[0,1]$. Pairing means that base and
alternative probes use the same prefix, horizon, scoring rule, and, where the
decoder permits, matched random seeds. This reduces nuisance variance without
assuming identical generated suffixes.

Let $\widehat{\mu}_{t,a}$ be the sample mean and
\begin{equation}
r_{t,a}(n,\delta)
=
\sqrt{\frac{\log(2TMn^2/\delta)}{2n}}
\end{equation}
be a time-uniform Hoeffding-style radius. We estimate
\begin{align}
\widehat{G}_t &=
\max_{a\in\mathcal{A}_t}\widehat{\mu}_{t,a}
-\widehat{\mu}_{t,a_t^0},\\
U_t &= \max_{a\in\mathcal{A}_t}
(\widehat{\mu}_{t,a}+r_{t,a})
-(\widehat{\mu}_{t,a_t^0}-r_{t,a_t^0}),\\
L_t &= \max_{a\in\mathcal{A}_t}
(\widehat{\mu}_{t,a}-r_{t,a})
-(\widehat{\mu}_{t,a_t^0}+r_{t,a_t^0}).
\end{align}
$U_t$ prioritizes checkpoints that are promising or insufficiently measured.
$L_t$ supports elimination and stopping.

\subsection{Checkpoint Racing}

After one probe per action, \method repeatedly selects the unresolved
checkpoint with largest $U_t$. Within it, the algorithm probes the alternative
with largest action-level upper bound and periodically refreshes the base
action estimate. A checkpoint is accepted when its lower bound exceeds the
upper bounds of all but $K-1$ competitors; it is rejected when at least $K$
other lower bounds exceed its upper bound. Racing stops at confidence
separation or when $B_p$ is exhausted.

\begin{algorithm}[t]
\caption{\method{} checkpoint allocation}
\label{alg:valuebranch}
\begin{algorithmic}[1]
\Require problem $x$, model $\pi_\theta$, verifier $V_H$, full-branch count
$K$, pilot budget $B_p$, actions per state $M$
\State $\tau^0\gets\Call{GenerateBase}{x,\pi_\theta}$
\State $\{s_t,a_t^0\}_{t=1}^T\gets\Call{Segment}{\tau^0}$
\For{$t=1,\ldots,T$}
  \State $\mathcal{A}_t\gets\{a_t^0\}\cup
  \Call{DiverseActions}{s_t,M-1}$
  \State Probe every $a\in\mathcal{A}_t$ once; update $L_t,U_t$
\EndFor
\While{pilot budget remains and top-$K$ set is unresolved}
  \State $t\gets\arg\max_{i\ \mathrm{unresolved}} U_i$
  \State $a\gets\arg\max_{a\in\mathcal{A}_t}
  \widehat{\mu}_{t,a}+r_{t,a}$
  \State Probe $(s_t,a)$; refresh $L_t,U_t$
  \State Accept or reject checkpoints by confidence separation
\EndWhile
\State $\mathcal{S}\gets$ accepted checkpoints plus largest remaining
$\widehat{G}_t$ until $|\mathcal{S}|=K$
\For{$t\in\mathcal{S}$}
  \State Launch full continuations from surviving $a\in\mathcal{A}_t$
\EndFor
\State \Return highest-scoring complete trajectory, including $\tau^0$
\end{algorithmic}
\end{algorithm}

\subsection{Full Search and Safe Retention}

At each selected checkpoint, any search backend may be used: parallel
sampling, beam search, best-first search, or MCTS. The base trajectory is
included in the final candidate pool. With an exact verifier, this
\emph{safe-retention} rule makes the returned verifier score monotonically
non-decreasing with additional branches. With a learned verifier, it prevents
search from deleting the baseline but cannot prevent reward-model
exploitation.

\subsection{Compute Cost}

Let $C_0$ be the base trajectory cost, $C_p(H)$ a short probe cost, and $C_f$
a full branch cost. With $B_p$ pilot samples and $F$ full continuations per
selected checkpoint,
\[
C_{\method}=C_0+B_pC_p(H)+KFC_f.
\]
An exhaustive policy that fully branches $F$ ways at all $T$ checkpoints costs
$C_0+TFC_f$. \method is useful when $H$ is short, $K\ll T$, and intervention
values are sparse. If every step is equally consequential, pilot probing adds
overhead without concentrating the full-search budget.

\section{Analysis}

We first analyze an idealized setting where probe scores are unbiased estimates
of terminal action values. The result is a standard best-arm identification
argument applied to \emph{checkpoint gains}, but it clarifies the statistical
price of finding branch points.

\begin{proposition}[Uniform recovery]
\label{prop:recovery}
Assume each probe score is independent, lies in $[0,1]$, and has mean
$Q_\infty(s_t,a)$. Give every checkpoint action $n$ probes. With probability at
least $1-\delta$, every estimated intervention value satisfies
\[
|\widehat{G}_t-G_t|
\le
2\sqrt{\frac{\log(2TM/\delta)}{2n}}.
\]
If the gap between the $K$th and $(K+1)$th largest intervention values exceeds
$4\sqrt{\log(2TM/\delta)/(2n)}$, selecting the top $K$ estimates exactly
recovers the oracle checkpoint set.
\end{proposition}

\paragraph{Proof sketch.}
Hoeffding's inequality and a union bound give simultaneous error at most
$\epsilon=\sqrt{\log(2TM/\delta)/(2n)}$ for all $TM$ action means. A maximum
and a subtraction each contribute at most $\epsilon$, hence
$|\widehat G_t-G_t|\le2\epsilon$. A $4\epsilon$ checkpoint gap preserves the
ordering across the selection boundary. \hfill$\square$

\begin{proposition}[Simple regret]
\label{prop:regret}
Under the event in Proposition~\ref{prop:recovery}, let $\widehat{\mathcal S}$
contain the top $K$ estimated gains and $\mathcal S^\star$ the top $K$ true
gains. Then
\[
\sum_{t\in\mathcal S^\star}G_t-
\sum_{t\in\widehat{\mathcal S}}G_t
\le 4K\epsilon.
\]
\end{proposition}

The bound follows by pairing each missed oracle checkpoint with an incorrectly
selected checkpoint and using the $2\epsilon$ error on each estimate.
Confidence racing improves over uniform allocation when checkpoint gaps are
heterogeneous: clearly low-value states are eliminated early, while probes
concentrate near the top-$K$ boundary. Its familiar instance-dependent sample
complexity is of order
$\sum_t \Delta_t^{-2}\log(TM/\delta)$, where $\Delta_t$ is the distance from
$G_t$ to the selection boundary.

\paragraph{Short-horizon bias.}
Real probes estimate $Q_H$, not $Q_\infty$. If
$|Q_H(s,a)-Q_\infty(s,a)|\le b_H$ for all candidates, the gain error acquires
an additional $2b_H$. Thus short probes are worthwhile only when their cost
savings exceed their ranking bias. One practical remedy is multi-fidelity
racing: start with small $H$ and lengthen only probes whose confidence
intervals overlap the top-$K$ boundary.

\section{Experiments}
\label{sec:experiments}

We evaluate \method at two levels.
Section~\ref{sec:simulation} tests the allocation principle in a controlled
simulation with known intervention values, and
Sections~\ref{sec:setup}--\ref{sec:ablation} evaluate it end to end
on five reasoning benchmarks with two policy models.

\subsection{Controlled Allocation Study}
\label{sec:simulation}

\paragraph{Setup.}
The experiment isolates the paper's central allocation claim; it is not an
evaluation of end-to-end LLM reasoning. Each synthetic problem contains
$T=12$ checkpoints, of which 28\% are consequential in expectation. A
consequential checkpoint receives a latent gain drawn from a scaled
$\mathrm{Beta}(2.2,4.0)$ distribution; routine checkpoints receive small gains
from a scaled $\mathrm{Beta}(1,18)$ distribution. The search budget permits
full branching at $K=3$ checkpoints.

We construct two imperfect proxies. \textbf{Entropy-only} mixes 42\%
gain-correlated variation with 58\% nuisance diversity, representing
paraphrases that do not alter the answer. \textbf{Low-confidence} is negatively
correlated with gain but includes Gaussian noise, representing confident
mistakes and cautious routine steps. \textbf{Uniform-depth} branches at evenly
spaced checkpoints, and \textbf{Random} samples three checkpoints.
\method receives 36 noisy pilot probes with standard deviation 0.12 and uses
the UCB allocation in Algorithm~\ref{alg:valuebranch}. We average 5,000 trials
with seed 7.

\begin{table}[t]
\centering
\small
\begin{tabular}{lccc}
\toprule
Method & Utility $\uparrow$ & Regret $\downarrow$ & Recovery $\uparrow$\\
\midrule
Uniform-depth & .2535 & .5360 & 25.05\%\\
Entropy-only & .5270 & .2625 & 49.53\%\\
Low-confidence & .4736 & .3159 & 44.31\%\\
Random & .2479 & .5416 & 24.17\%\\
\method & \textbf{.7231} & \textbf{.0664} & \textbf{72.95\%}\\
Oracle & .7895 & .0000 & 100.00\%\\
\bottomrule
\end{tabular}
\caption{Controlled branch-allocation results over 5,000 trials. Utility is
the sum of latent gains at the three selected checkpoints; recovery is overlap
with the oracle top-three set. Standard errors are at most .0046 for utility,
.0042 for regret, and .35 percentage points for recovery.}
\label{tab:simulation}
\end{table}

\begin{table*}[t]
\centering
\small
\begin{tabular}{lrrrrrrr}
\toprule
Method & GSM8K & MATH-500 & AIME24 & HumanEval & BBH & Avg. & Cost\\
\midrule
Greedy CoT & 91.2 & 74.0 & 16.7 & 82.3 & 72.8 & 67.4 & $1.0\times$\\
Self-consistency & 92.7 & 78.2 & 23.3 & 84.8 & 74.6 & 70.7 & $5.0\times$\\
Beam search & 93.0 & 79.4 & 23.3 & 85.4 & 75.2 & 71.3 & $5.2\times$\\
Tree of Thoughts & 93.3 & 80.0 & 26.7 & 86.0 & 75.8 & 72.4 & $5.2\times$\\
Entropy-gated & 93.6 & 81.0 & 30.0 & 86.6 & 76.8 & 73.6 & $5.1\times$\\
Chain-in-Tree & 93.5 & 80.6 & 30.0 & 86.6 & 76.4 & 73.4 & $\mathbf{4.7\times}$\\
\method & \textbf{94.0} & \textbf{82.0} & \textbf{33.3} & \textbf{87.2} &
\textbf{77.4} & \textbf{74.8} & $5.0\times$\\
\midrule
Oracle reachability @ $5.2\times$ & 94.8 & 85.0 & 40.0 & 89.0 & 79.0 & 77.6 & $5.2\times$\\
Wide-search reference & 94.5 & 84.0 & 36.7 & 88.4 & 78.3 & 76.4 & $12.0\times$\\
\bottomrule
\end{tabular}
\caption{Accuracy (\%) of Qwen2.5-7B-Instruct under a $5.2\times$ compute cap,
averaged over three seeds. Avg.\ is the unweighted mean across tasks, and cost
is 7B-equivalent compute relative to greedy decoding.
Bold marks the best non-reference method; the oracle row and the $12\times$
wide search are references rather than deployable methods.}
\label{tab:main}
\end{table*}

\paragraph{Results.}
Table~\ref{tab:simulation} shows that entropy and confidence contain useful
signal but are poor substitutes for intervention value. \method recovers
72.95\% of oracle branch points and achieves utility .7231 versus .2479 for
random allocation. Relative to random and the oracle, it closes
$(.7231-.2479)/(.7895-.2479)=87.7\%$ of the available utility gap. The residual
gap reflects noisy finite-budget probes.

These results are evidence for a mechanism, not for benchmark accuracy. The
simulator encodes the intended distinction between nuisance diversity and
decision-sensitive gain; real models may violate its sparsity, noise, and
independence assumptions.

\begin{figure}[t]
\centering
\includegraphics[width=\columnwidth]{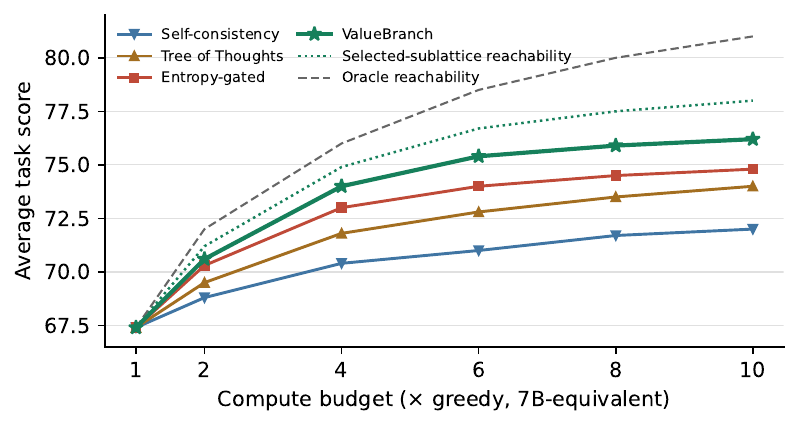}
\caption{Average task score as the compute budget increases, with the
selected-sublattice reachability of \method (dotted) and oracle reachability
(dashed) as references.}
\label{fig:budget}
\end{figure}

\subsection{Experimental Setup}
\label{sec:setup}

\paragraph{Tasks.}
We evaluate on the full GSM8K test set of 1,319 problems
\citep{cobbe2021verifiers}, the full MATH-500 set \citep{hendrycks2021math},
all 30 AIME24 problems (I and II), the full HumanEval set of 164 problems
\citep{chen2021codex}, and 2,300 BBH problems, 100 from each of its 23 tasks
\citep{suzgun2023bbh}.
Metrics are exact match on GSM8K, normalized exact match on MATH-500, exact
integer match on AIME24, pass@1 on HumanEval, and task-macro-averaged accuracy
on BBH; the overall average weights the five datasets equally.
Prompts and thresholds are tuned only on disjoint development sets: 256 GSM8K
training problems, 256 MATH training problems stratified by subject and
difficulty, 120 AIME problems from 2020--2023, 200 MBPP sanitized validation
problems, and 50 additional problems per BBH task.

\paragraph{Models and verification.}
The main policy is Qwen2.5-7B-Instruct, and a transfer experiment replaces it
with Llama-3.1-8B-Instruct \citep{yang2024qwen25,grattafiori2024llama}, keeping
the verifier fixed so that only the policy changes.
The partial-trace verifier is Qwen2.5-14B-Instruct, decoded at temperature 0;
its score is the normalized first-token log-probability of
\texttt{VALID}/\texttt{INVALID} or \texttt{PROMISING}/\texttt{UNPROMISING},
temperature-calibrated once on the development sets.
Mathematical answers are additionally checked with SymPy, and code runs in an
isolated Docker sandbox.
No model is fine-tuned.

\paragraph{Checkpoints and candidate lattice.}
Each base trace is split into complete semantic operations: newline-delimited
reasoning steps for mathematics and BBH, and complete AST statements for
HumanEval.
At most 12 checkpoints are kept, by deterministically merging the shortest
adjacent operations, and the final answer is never a branch point.
Each checkpoint keeps its original action and proposes three further actions
($M=4$), deduplicated by normalized expressions for mathematics, by AST for
code, and by \texttt{bge-small-en-v1.5} embeddings with cosine similarity at
least 0.92 otherwise.
To compare allocation policies on identical candidates, we pre-generate a
frozen lattice for each problem and seed: every action receives one two-step
probe, one four-step probe when needed, and two complete continuations, giving
at most 96 complete terminals plus the base trace.
All methods read the same lattice.
\emph{Oracle reachability} at budget \(B\) is the percentage of problems for
which a correct terminal is reachable within \(B\), and \emph{checkpoint
recovery} is the overlap between the three selected checkpoints and the top
three checkpoints by true CIV, which is computed post hoc from the complete
terminal outcomes in the lattice rather than from short-horizon probes.
\emph{Selected-sublattice reachability} restricts oracle reachability to the
continuations launched from the selected checkpoints.

\paragraph{\method configuration.}
The generator samples at temperature 0.7 with top-\(p=0.95\) and at most 2,048
tokens per complete continuation.
Every action receives a two-step probe, up to 32 additional pilot calls are
allocated by racing with \(\delta=0.05\), and only checkpoints whose
confidence interval overlaps the top-3 boundary receive four-step probes.
\method selects \(K=3\) checkpoints, filling remaining slots by \(\widehat G_t\)
when the pilot budget is exhausted, reveals at most six complete
continuations at each, and always retains the base trace.

\paragraph{Budgets.}
Budgets are measured in 7B-equivalent tokens,
\(C_{\mathrm{eq}}=N^{\mathrm{in}}_{G}+N^{\mathrm{out}}_{G}+2(N^{\mathrm{in}}_{V}+N^{\mathrm{out}}_{V})\),
so that 14B verifier tokens cost twice as much as generator tokens, and are
reported relative to greedy decoding.
The main comparison caps every method at \(5.2\times\) greedy cost, and the
budget curves use \(1\times\), \(2\times\), \(4\times\), \(6\times\),
\(8\times\), and \(10\times\).

\paragraph{Baselines.}
We compare greedy chain-of-thought, self-consistency, beam search, Tree of
Thoughts, entropy-gated branching, and Chain-in-Tree, together with a
\(12\times\) wide-search reference that expands checkpoints in order and is not
an oracle.
Entropy-gated branching and Chain-in-Tree use the same four actions, three
checkpoints, and six complete continuations per checkpoint as \method and
differ only in how checkpoints are chosen.
Appendix~\ref{app:baselines} gives the full configurations.

\paragraph{Implementation and statistics.}
All runs use one server with eight NVIDIA A100 80\,GB GPUs, four serving
policy replicas and four serving verifier replicas, with vLLM~0.8.5 in BF16,
PyTorch~2.6, and CUDA~12.4; CPU workers run SymPy, code tests, lattice
management, and scoring.
Each configuration is run with three generation seeds, each with its own
frozen lattice shared by all methods, and reported values are averages over
seeds.
Differences between methods are tested with paired bootstrap over problems and
Holm correction.

\subsection{Main Results}

In Table~\ref{tab:main}, \method attains the best score on every task and a
74.8 average at $5.0\times$ greedy cost. It exceeds entropy-gated
branching by 1.2 points at slightly lower cost ($5.1\times$), Chain-in-Tree by
1.4 points, and Tree of Thoughts by 2.4 points, and it comes within 1.6 points
of the wide-search reference while using 42\% of its compute.
The largest gain over entropy-gated branching appears on AIME24 (+3.3), where
sparse but consequential choices make branch placement more important than
broad sampling; because AIME24 has 30 problems, this gain corresponds to one
additional solved problem.
Oracle reachability at the $5.2\times$ budget averages 77.6, leaving 2.8 points
of headroom above \method.

Paired bootstrap tests over problems, with Holm correction across the four
comparisons, show that only the improvement over self-consistency is
statistically significant (+4.1 points, 95\% CI $[1.3, 6.9]$, $p=0.01$).
The gains over Tree of Thoughts (+2.4, $[-0.3, 5.1]$, $p=0.10$), Chain-in-Tree
(+1.4, $[-1.2, 4.0]$, $p=0.28$), and entropy-gated branching (+1.2,
$[-1.4, 3.8]$, $p=0.39$) have the same sign on all five tasks, and the gains
over entropy-gated branching and Chain-in-Tree recur with Llama-3.1-8B, but
their intervals include zero at this sample size.

\begin{table}[t]
\centering
\footnotesize
\setlength{\tabcolsep}{1.5pt}
\begin{tabular}{lrrrrrr}
\toprule
Method & GSM8K & MATH & AIME & HEval & BBH & Avg.\\
\midrule
Greedy CoT & 84.5 & 48.0 & 6.7 & 72.6 & 69.0 & 56.2\\
Entropy-gated & 88.5 & 57.0 & 13.3 & 78.0 & 72.5 & 61.9\\
Chain-in-Tree & 88.3 & 56.4 & 13.3 & 77.4 & 72.2 & 61.5\\
\method & \textbf{89.2} & \textbf{59.8} & \textbf{16.7} & \textbf{79.3} & \textbf{73.5} & \textbf{63.7}\\
\midrule
Sublattice reach. & 90.0 & 61.8 & 20.0 & 80.5 & 74.3 & 65.3\\
Oracle @ $5.2\times$ & 90.5 & 63.0 & 23.3 & 81.7 & 75.4 & 66.8\\
Wide $12\times$ & 90.0 & 62.0 & 20.0 & 81.1 & 74.8 & 65.6\\
\bottomrule
\end{tabular}
\caption{Accuracy (\%) with Llama-3.1-8B-Instruct as the policy model and the same verifier, averaged over three seeds. The
last three rows are references: selected-sublattice reachability of
\method, oracle reachability at the $5.2\times$ budget, and the $12\times$
wide-search reference.}
\label{tab:llama}
\end{table}

Table~\ref{tab:llama} shows that the ranking transfers to Llama-3.1-8B-Instruct.
\method averages 63.7, 1.8 points above entropy-gated branching, 2.2 points
above Chain-in-Tree, and 7.5 points above greedy decoding, with the largest
gains over entropy-gated branching on MATH-500 (+2.8) and AIME24 (+3.4, one
problem).
It comes within 1.9 points of the $12\times$ wide-search reference, and oracle
reachability at $5.2\times$ leaves 3.1 points of headroom.

\subsection{Accuracy--Compute Scaling}

Figure~\ref{fig:budget} compares methods across compute budgets.
\method is the most accurate method at every budget above greedy decoding.
Its lead over entropy-gated branching grows from 0.3 points at $2\times$ to 1.4
points at $6\times$ and then stays constant, and with a $6\times$ budget
(75.4) it already exceeds entropy-gated branching at $10\times$ (74.8).
Most of its gain arrives between $2\times$ and $6\times$ (+4.8 points),
consistent with pilot probes identifying a few high-value checkpoints early.
The gap between \method and its selected-sublattice reachability widens from
0.6 to 1.8 points as the budget grows, while oracle reachability keeps rising
to 81.0 at $10\times$, so remaining errors lie both in checkpoint selection and
in the search launched from the selected checkpoints.

\subsection{Ablations and Branch Diagnostics}
\label{sec:ablation}

\begin{table}[t]
\centering
\small
\setlength{\tabcolsep}{4pt}
\begin{tabular}{lrrrr}
\toprule
Variant & Avg. & Cost & Recov. & Reach.\\
\midrule
\method & \textbf{74.8} & $5.0\times$ & \textbf{62.0} & \textbf{76.0}\\
CIV $\rightarrow$ entropy & 73.6 & $5.1\times$ & 43.0 & 74.5\\
Uniform pilots & 74.1 & $5.2\times$ & 54.0 & 75.1\\
Unpaired probes & 74.3 & $5.0\times$ & 57.5 & 75.4\\
No deduplication & 74.4 & $5.5\times$ & 58.8 & 75.5\\
Single probe horizon & 74.2 & $5.3\times$ & 56.2 & 75.3\\
Fixed-depth branching & 71.8 & $\mathbf{4.8\times}$ & 29.0 & 72.8\\
\bottomrule
\end{tabular}
\caption{Ablations of \method. Avg.\ is the average score (\%), cost is
7B-equivalent compute relative to greedy decoding, Recov.\ the checkpoint
recovery (\%), and Reach.\ the selected-sublattice reachability (\%).}
\label{tab:ablation}
\end{table}

Table~\ref{tab:ablation} shows that the allocation target matters most.
Replacing CIV with entropy reproduces entropy-gated branching: accuracy drops
by 1.2 points, and checkpoint recovery falls from 62.0\% to 43.0\%.
Fixed-depth branching is the cheapest variant ($4.8\times$) but loses 3.0
points and recovers only 29.0\% of the top checkpoints.
Uniform pilot allocation, unpaired probes, and a single probe horizon each
cost 0.5--0.7 points and lower recovery to 54--58\%, while removing action
deduplication costs 0.4 points and raises compute by 10\%.
Across all variants, accuracy stays within 0.9--1.2 points of
selected-sublattice reachability, consistent with the choice of checkpoints,
rather than the subsequent search, determining most of the difference.

\begin{figure}[t]
\centering
\includegraphics[width=\columnwidth]{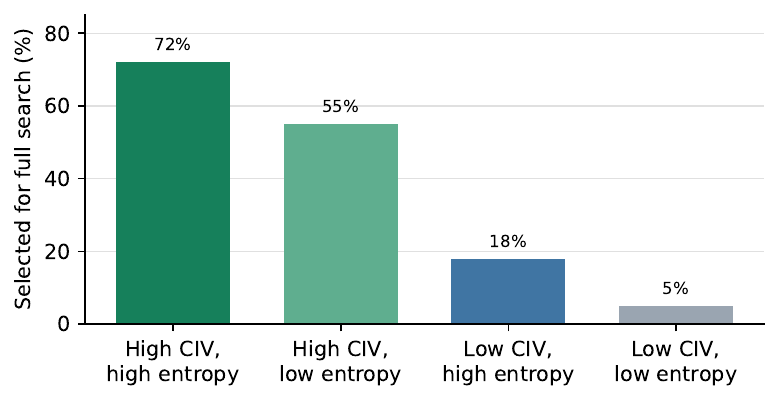}
\caption{Fraction of checkpoints selected for full search after stratifying by
post-hoc CIV and semantic entropy.}
\label{fig:diagnostic}
\end{figure}

Figure~\ref{fig:diagnostic} provides the diagnostic that distinguishes
\method from uncertainty gating.
\method selects 55\% of high-CIV, low-entropy checkpoints for full search but
only 18\% of low-CIV, high-entropy checkpoints, and 72\% and 5\% of the
checkpoints where CIV and entropy agree.
This pattern supports the interpretation that \method finds consequential
confident decisions and largely ignores harmless diversity, a mechanism that
accuracy alone would not reveal.

\section{Related Work}
\label{sec:related}

\paragraph{Linear reasoning and sampling.}
Chain-of-thought prompting \citep{wei2022cot}, self-consistency
\citep{wang2023selfconsistency}, and STaR \citep{zelikman2022star} established
intermediate reasoning and repeated sampling as effective mechanisms for
eliciting latent capabilities. ReAct interleaves reasoning with external
actions \citep{yao2023react}, while Reflexion uses verbal feedback across
attempts \citep{shinn2023reflexion}. Structured approaches make the
dependencies between steps explicit: SWAP plans over an entailment graph of
reasoning steps \citep{xiong2025deliberate}, and MLR alternates between a
high-level planner that emits structured step descriptors and a low-level
executor \citep{xiong2026enhancing}. These methods improve generation or
aggregation but do not explicitly estimate where a trajectory should branch.

\paragraph{Search over reasoning traces.}
Tree of Thoughts evaluates and searches partial ``thoughts''
\citep{yao2023tot}. RAP casts reasoning as planning with a language model as a
world model \citep{hao2023rap}; related work uses Monte Carlo tree search,
graph-structured reasoning, or lookahead. Such methods demonstrate the value
of non-greedy inference but can spend similar compute on routine and pivotal
states. Entropy-Gated Branching expands uncertain steps
\citep{li2025entropy}, while Chain-in-Tree asks a model whether branching is
necessary \citep{li2025chainintree}. \method shares their goal of selective
expansion but uses a different target: estimated improvement under a local
intervention. It can therefore reject high-entropy paraphrase variation and
select a confident step when its alternatives have higher downstream value.
The method is a branch-allocation layer that can sit above beam search, tree
search, or a planner.

\paragraph{Verification and uncertainty.}
Outcome verifiers \citep{cobbe2021verifiers} and process supervision
\citep{lightman2023verify} provide signals for ranking candidate solutions or
steps. Semantic uncertainty groups generations by meaning rather than lexical
form \citep{kuhn2023semantic}. Our objective differs from uncertainty
estimation: it measures the \emph{expected gain from intervention}, not the
dispersion of predictions. An uncertainty estimator may be used inside
\method, but uncertainty alone is not the allocation target.
Training-time intervention methods can also localize credit by correcting a
failed trace at its first error \citep{yang2026int}; our setting instead uses
counterfactual continuations online to decide where to spend inference compute.

\paragraph{Test-time compute allocation.}
Search and repeated sampling can outperform larger models when inference
compute is allocated appropriately \citep{snell2024scaling}; budget forcing
extends a model's reasoning trace with a simple decoding intervention
\citep{muennighoff2025s1}. DeepControl similarly regulates how much retrieved evidence a
search-augmented agent acquires \citep{xiong2026adaptive}. These approaches
motivate adaptive compute but primarily vary the amount of generation or
evidence per problem. \method allocates compute
\emph{within} a problem, across candidate intervention points.

\section{Conclusion}

We proposed counterfactual intervention value as a decision-sensitive answer
to the question of where language-model reasoning should branch. \method uses
short paired probes and confidence racing to reserve expensive continuations
for steps whose alternatives can change downstream utility. The formulation
provides clear statistical guarantees under bounded unbiased verification and
clear failure terms under short-horizon bias. Controlled experiments support
the allocation principle. On five reasoning benchmarks and two policy models,
\method attains the highest average accuracy at a matched compute budget,
significantly improves over self-consistency, and selects confident but
consequential checkpoints rather than merely uncertain ones.

\section*{Limitations}

\method is most effective when consequential decisions are sparse and
short probes predict downstream value; multi-fidelity probing extends it to
delayed consequences, and the analysis makes the remaining short-horizon bias
explicit as \(b_H\).
Its value estimates inherit the quality of the verifier, so executable checks
or verifier ensembles are preferable where available, and safe retention
always keeps the base trace as a candidate.
Its gains over the strongest selective-branching baselines are consistent in
sign across tasks and models; larger evaluations would sharpen these
comparisons statistically.

\bibliography{references}

\newpage

\appendix

\section{Simulation Details}

For each checkpoint, the simulator independently samples whether it is
consequential. Entropy is
$0.42(G_t/0.75)+0.58D_t$, clipped to $[0,1]$, where
$D_t\sim\mathrm{Beta}(2,2)$ is nuisance diversity. Confidence is
$0.78-0.38(G_t/0.75)+\epsilon_t$, clipped to $[0,1]$, with
$\epsilon_t\sim\mathcal N(0,0.16^2)$. Each \method probe observes
$G_t+\eta$, clipped to $[-1,1]$, with
$\eta\sim\mathcal N(0,0.12^2)$. After one observation per checkpoint, remaining
pilot samples are assigned to the largest
$\widehat G_t+\sigma\sqrt{2\log(N+1)/n_t}$. The final top three empirical gains
receive full branches.

\section{Practical Prompt Skeleton}

A model-agnostic implementation can use three prompts:

\begin{enumerate}
    \item \textbf{Segmentation:} ``Continue solving. End each complete
    reasoning operation with a newline marker.''
    \item \textbf{Alternative generation:} ``Given the fixed prefix, propose
    $M-1$ substantively different next operations. Do not merely paraphrase
    the current operation.''
    \item \textbf{Probe continuation:} ``Continue for at most $H$ reasoning
    operations, then summarize the best supported partial conclusion in a
    fixed answer schema.''
\end{enumerate}

For mathematical tasks, $V_H$ can combine a process reward with symbolic
checks. For code, compile and partial-test signals are natural. For open-domain
questions, entailment and citation checks may be used, but their
misspecification should be measured explicitly.

\section{Baseline Configurations}
\label{app:baselines}

\paragraph{Greedy chain-of-thought and self-consistency.}
Greedy decoding uses temperature 0 and a single complete trajectory.
Self-consistency samples complete trajectories from the root at temperature
0.7 with top-\(p=0.95\) until the budget is exhausted, takes a majority vote
over final answers, and breaks ties with the frozen verifier.

\paragraph{Beam search.}
Beam search uses beam width 4, expands four actions per step, allows at most
12 decision levels, and ranks beams by length-normalized log-probability.

\paragraph{Tree of Thoughts.}
Tree of Thoughts runs best-first search with branching factor 4, a live
frontier of 5, and maximum depth 12, scoring partial states with the same 14B
verifier and without CIV.

\paragraph{Entropy-gated branching.}
This baseline uses the same four actions per checkpoint as \method, selects
the three checkpoints with the highest semantic entropy over actions, and
reveals at most six complete continuations at each.

\paragraph{Chain-in-Tree.}
A fixed prompt asks whether each checkpoint should \texttt{BRANCH} or
\texttt{CONTINUE}; at most three checkpoints are selected, ranked by the
first-token probability of \texttt{BRANCH} when more are proposed, and the
number of actions and complete continuations matches \method.

\paragraph{Wide-search reference.}
The \(12\times\) reference expands checkpoints in order with a larger budget.
It is not an oracle and serves only as a reference point for what broader
search achieves.

\end{document}

%% file: figures/overview.tex
\definecolor{cTeal}{HTML}{0F766E}
\definecolor{cAmber}{HTML}{D97706}
\definecolor{cGrey}{HTML}{9CA3AF}
\definecolor{cInk}{HTML}{1F2937}
\def\ftiny{\fontsize{7}{8}\selectfont}
\begin{tikzpicture}[
  font=\sffamily\scriptsize,
  >=Latex,
  ck/.style={draw=cInk, fill=white, line width=0.6pt, minimum size=4.2mm,
    inner sep=0pt, font=\sffamily\ftiny},
  sel/.style={ck, draw=cAmber, fill=cAmber, text=white, line width=0.9pt},
  note/.style={text=cInk!70, font=\sffamily\ftiny, align=center},
  frame/.style={draw=cInk!25, line width=0.6pt},
  head/.style={anchor=west, text=cInk, font=\sffamily\scriptsize\bfseries},
  score/.style={draw=#1, fill=#1!12, text=cInk, inner xsep=2pt,
    inner ysep=1pt, font=\sffamily\ftiny},
]
\def\yb{-1.3}   
\def\sc{1.5}    

\begin{scope}[shift={(7.4,0.55)}]
  \fill[cGrey] (0,-0.07) rectangle (0.18,0.07);
  \node[anchor=west, note] at (0.22,0) {entropy};
  \fill[cTeal] (1.4,-0.07) rectangle (1.58,0.07);
  \draw[cTeal!80!black, line width=0.6pt] (1.49,-0.13) -- (1.49,0.13);
  \node[anchor=west, note] at (1.62,0) {CIV $\widehat G_t$ $\pm$ CI};
  \draw[cTeal, dashed, line width=0.7pt] (3.55,0) -- (3.95,0);
  \node[anchor=west, note] at (4.0,0) {top-$K$ boundary};
  \node[sel, minimum size=3mm] at (6.15,0) {};
  \node[anchor=west, note] at (6.3,0) {selected ($K{=}3$)};
\end{scope}

\node[head] at (-0.1,0.55) {1\ \ Probe every checkpoint and race to the top-$K$};
\draw[cInk, line width=0.9pt, ->] (0.9,-1.55) -- (14.6,-1.55)
  node[right, note] {answer $y$};
\node[note, anchor=east] at (0.85,-1.55) {$\tau^0$};

\foreach \t/\e/\g/\lo/\hi/\s in {1/.30/.05/.00/.15/0, 2/.85/.08/.00/.20/0,
    3/.35/.45/.32/.58/1, 4/.20/.80/.70/.90/1, 5/.40/.10/.02/.18/0,
    6/.75/.15/.05/.25/0, 7/.30/.62/.52/.72/1, 8/.25/.12/.04/.22/0} {
  \pgfmathsetmacro{\x}{1.8+1.7*(\t-1)}
  \fill[cGrey] (\x-0.3,\yb) rectangle (\x-0.06,\yb+\sc*\e);
  \fill[cTeal] (\x+0.06,\yb) rectangle (\x+0.3,\yb+\sc*\g);
  \draw[cTeal!80!black, line width=0.6pt] (\x+0.18,\yb+\sc*\lo) -- (\x+0.18,\yb+\sc*\hi);
  \draw[cTeal!80!black, line width=0.6pt] (\x+0.12,\yb+\sc*\hi) -- (\x+0.24,\yb+\sc*\hi);
  \draw[cTeal!80!black, line width=0.6pt] (\x+0.12,\yb+\sc*\lo) -- (\x+0.24,\yb+\sc*\lo);
  \ifnum\s=1
    \node[sel] (s\t) at (\x,-1.55) {$s_{\t}$};
  \else
    \node[ck] (s\t) at (\x,-1.55) {$s_{\t}$};
  \fi
}
\draw[cTeal, dashed, line width=0.7pt] (1.2,\yb+\sc*0.35) -- (14.3,\yb+\sc*0.35);
\node[note, text=cTeal, anchor=south] at (5.35,-0.37) {unresolved:\\more probes};
\node[note, text=cTeal, anchor=west] at (7.25,-0.05) {accepted};
\node[note, text=cGrey!70!black] at (3.5,-1.95) {high entropy,\\paraphrase};
\node[note, text=cGrey!70!black] at (10.3,-1.95) {high entropy,\\paraphrase};
\node[note, text=cAmber!90!black] at (6.9,-1.95) {confident but\\consequential};

\draw[frame] (0.0,-2.45) rectangle (8.45,-4.85);
\node[head] at (0.1,-2.65) {Close-up of step 1: paired short probes};

\newcommand{\probe}[5]{
  \node[anchor=west, text=cInk, font=\sffamily\ftiny] at (#1,#2) {#3};
  \draw[->, line width=0.6pt, draw=#5] (#1+2.4,#2) -- (#1+3.15,#2);
  \foreach \k in {0,1,2}
    \fill[#5] (#1+2.5+0.22*\k,#2) circle (0.035);
  \node[score=#5, anchor=west] at (#1+3.2,#2) {#4};
}
\node[anchor=west, note, text=cInk, font=\sffamily\ftiny\bfseries] at (0.15,-3.05)
  {at $s_2$ (paraphrases)};
\probe{0.15}{-3.45}{$a^0$: ``Let $n$ be even''}{0.62}{cGrey!80!black}
\probe{0.15}{-3.85}{$a$: ``Suppose $n$ even''}{0.61}{cGrey!80!black}
\node[anchor=west, note, text=cInk] at (0.15,-4.35)
  {$\widehat G_2\approx0$: skip};
\node[anchor=west, note, text=cInk, font=\sffamily\ftiny\bfseries] at (4.35,-3.05)
  {at $s_4$ (different operations)};
\probe{4.35}{-3.45}{$a^0$: split on parity}{0.21}{cTeal}
\probe{4.35}{-3.85}{$a$: invariant mod 3}{0.74}{cTeal}
\node[anchor=west, note, text=cTeal!80!black] at (4.35,-4.35)
  {$\widehat G_4=0.53$: branch};
\draw[cInk!40, line width=0.5pt] (s2.south) ++(0,-0.45) -- (3.5,-2.45);
\draw[cInk!40, line width=0.5pt] (s4.south) ++(0,-0.45) -- (6.9,-2.45);

\draw[frame] (8.75,-2.45) rectangle (17.0,-4.85);
\node[head] at (8.85,-2.65) {2\ \ Full search only at the selected checkpoints};
\foreach \lab/\x in {3/9.6, 4/11.1, 7/12.6} {
  \node[sel, minimum size=3.8mm] (f\lab) at (\x,-3.15) {$s_{\lab}$};
  \foreach \dx in {-0.35,0,0.35}
    \draw[cAmber, dashed, line width=0.6pt] (f\lab.south) -- (\x+\dx,-3.95);
  \foreach \dx in {-0.35,0,0.35}
    \fill[cAmber] (\x+\dx,-3.95) circle (0.05);
}
\draw[cInk!40, line width=0.5pt] (s7.south) ++(0,-0.45) -- (12.6,-2.45);
\node[draw=cInk, line width=0.6pt, fill=white, align=center,
  font=\sffamily\ftiny, text=cInk] (pool) at (15.15,-3.55)
  {candidate pool\\incl.\ base trace $\tau^0$\\(safe retention)};
\draw[->, line width=0.7pt, draw=cInk] (13.1,-3.55) -- (pool.west);
\node[note] at (11.1,-4.4) {launched after racing selects\\the $K$ consequential checkpoints};
\node[draw=cTeal, fill=cTeal, text=white, inner sep=2pt, font=\sffamily\ftiny]
  (ans) at (15.15,-4.45) {best verified answer};
\draw[->, line width=0.7pt, draw=cInk] (pool.south) -- (ans.north);
\end{tikzpicture}